%% file: main.tex
\documentclass[letterpaper]{article}
\usepackage[preprint]{aaai2027}

\usepackage[hyphens]{url}
\usepackage{graphicx}
\usepackage{natbib}
\usepackage{caption}
\usepackage{amsmath}
\usepackage{amssymb}
\usepackage{booktabs}
\usepackage{array}
\usepackage{tabularx}
\usepackage{xcolor}
\usepackage{colortbl}

\definecolor{degradationYellow}{RGB}{255,244,179}
\definecolor{degradationRed}{RGB}{255,210,210}
\newcommand{\moderatedeg}[1]{\cellcolor{degradationYellow}#1}
\newcommand{\strongdeg}[1]{\cellcolor{degradationRed}#1}

\title{Robust3R: Feed-Forward 3D Reconstruction from Unreliable Multimodal Data}
\author{
    Ramil Khafizov\textsuperscript{\rm 1},
    Artem Komarichev\textsuperscript{\rm 1},
    Ruslan Rakhimov\textsuperscript{\rm 2},\\
    Matvey Zaitsev\textsuperscript{\rm 1},
    Peter Wonka\textsuperscript{\rm 3},
    Evgeny Burnaev\textsuperscript{\rm 1,4}
}
\affiliations{
    \textsuperscript{\rm 1}Applied AI Institute,
    \textsuperscript{\rm 2}T-Tech,
    \textsuperscript{\rm 3}KAUST,
    \textsuperscript{\rm 4}AXXX\\
    ramilaidarovich@gmail.com
}

\begin{document}
\input{paper}

\bibliography{references}

\clearpage
\appendix
\setcounter{table}{0}
\renewcommand{\thetable}{S\arabic{table}}
\setcounter{figure}{0}
\renewcommand{\thefigure}{S\arabic{figure}}
\setcounter{equation}{0}
\renewcommand{\theequation}{S\arabic{equation}}
\raggedbottom
\twocolumn[{
\begin{center}
\Large\bfseries Supplementary Material
\end{center}
\input{benchmark-overview}
\par\bigskip
}]
\normalsize
\input{supplementary}
\end{document}

%% file: paper.tex
\maketitle

\begin{abstract}
Feed-forward 3D reconstruction increasingly exploits depth and camera
information, yet real-world sensor streams often contain missing observations,
noisy measurements, and inconsistent geometric priors. We introduce Robust3R,
a recurrent feed-forward model for reconstruction from unreliable multimodal
sequences. Robust3R treats depth as both an alternative observation source when
RGB is unavailable and auxiliary geometric guidance when RGB is present.
An interleaved evidence-to-prior feedback mechanism conditions geometric-prior
features on the evolving observation and persistent scene state before decoder
injection. We introduce a robustness benchmark across 7Scenes, NeuralRGBD, TUM,
ScanNet, and Bonn, systematically varying modality availability, prior reliability,
and sequence length from 25 to 500 frames. Robust3R remains competitive with
clean inputs while exhibiting only 6\% Chamfer degradation under strong joint
corruption of depth and camera priors on NeuralRGBD, compared with 326\% and
815\% for MapAnything and Pow3R, respectively. During sustained RGB dropout on ScanNet, Robust3R achieves up to 90\% lower Chamfer distance than competing methods.
Beyond synthetic corruptions, Robust3R effectively integrates estimated geometric priors, reducing the input depth estimation error by up to 67\%.
Its fixed-size recurrent state enables causal reconstruction of long sequences without per-scene optimization or global alignment during inference. Code, benchmark, and additional results are available at \url{https://smileyenot983.github.io/robust3r/}.

\end{abstract}

\section{Introduction}

Recovering scene geometry and camera motion from images
is a fundamental computer vision problem. Classical
Structure-from-Motion (SfM) and Multi-View Stereo (MVS)
pipelines rely on correspondence estimation and iterative
optimization~\cite{schonberger2016structure,yao2018mvsnet}.
Feed-forward methods instead predict geometry directly
from data~\cite{fan2017point,wu2016learning,wang2024dust3r}.
DUSt3R~\cite{wang2024dust3r} and
MASt3R~\cite{leroy2024grounding} operate on image pairs,
VGGT~\cite{wang2025vggt} reasons jointly over multiple
views, and CUT3R~\cite{wang2025continuous} enables
causal reconstruction through a persistent scene state.

However, most of these methods treat RGB as the primary
source of scene evidence, even when depth measurements,
camera calibration, or pose estimates are available.

Prior-guided models begin to address this limitation. Pow3R~\cite{jang2025pow3r}
augments pairwise prediction with optional geometric information, but
multi-view reconstruction still requires a subsequent global alignment stage.
G-CUT3R~\cite{khafizov2025gcut3r} brings optional geometric guidance to
CUT3R through modality-specific encoders and zero-initialized decoder injection.
MapAnything~\cite{keetha2026mapanythinguniversalfeedforwardmetric} accepts
flexible observation types and avoids a separate alignment procedure, although
its global multi-view attention has quadratic complexity in the input token
count. However, the ability to incorporate geometric priors does not guarantee
robustness to their errors. In real sensor streams, RGB may be missing, depth
may be noisy or biased, pose estimates may drift, calibration may be inaccurate,
and priors may correspond to the wrong observation. The challenge is to exploit
informative geometric guidance without becoming dependent on its reliability.

We introduce Robust3R, a recurrent feed-forward model for reconstruction from heterogeneous and unreliable sensor inputs. To accommodate changing modality availability, Robust3R allows depth to serve either as auxiliary geometric guidance or as the primary observation when RGB is unavailable. To improve geometric-prior integration, we introduce an interleaved evidence-to-prior feedback mechanism that refines prior features using state-conditioned observations before decoder injection. This allows geometric guidance to be interpreted in the context of both the current measurement and the accumulated scene representation, supporting effective integration of both accurate and unreliable priors.

Robust3R processes a sequence causally in one recurrent pass and does not
perform per-scene optimization or global alignment.

Its fixed-size recurrent state enables incremental
inference beyond training sequence lengths.
To evaluate
the resulting robustness, we introduce a benchmark on 7Scenes~\cite{shotton2013scene}, NeuralRGBD~\cite{Azinovic_2022_CVPR}, TUM~\cite{sturm2012benchmark}, ScanNet~\cite{dai2017scannet} and Bonn~\cite{palazzolo2019refusion}. It covers 25--500-frame sequences and separates clean modality
combinations from missing RGB, corrupted priors, and priors taken
from incorrect observations.
Across these settings, Robust3R combines competitive clean-input accuracy
with resilience to corrupted priors and RGB outages, while maintaining
nearly constant inference memory through 500 frames.

Our primary contributions are as follows:
\begin{itemize}
    \item \textbf{Depth observations during RGB dropout.} Robust3R extends
    prior-guided recurrent reconstruction with a dedicated depth observation
    path, enabling reconstruction when RGB is unavailable but valid depth is
    present, while retaining CUT3R's fixed-size recurrent scene state.
    \item \textbf{Evidence-to-prior feedback.} An interleaved mechanism refines geometric-prior streams with state-conditioned observation features before residual injection, improving prior integration under both clean and corrupted inputs.
    \item \textbf{Robustness benchmark.} We evaluate feed-forward reconstruction across clean inputs, missing modalities, corrupted priors,
    incorrect priors, and sequence lengths from 25 to 500 frames.
\end{itemize}

\section{Related work}

\noindent\textbf{Structure from Motion.}
Classical SfM systems~\cite{schonberger2016structure,
hartley2003multiple,crandall2012sfm,jiang2013global}
recover geometry and cameras through feature correspondence
and iterative optimization. Despite advances in learned
matching~\cite{yi2016lift,dusmanu2019d2,tang2023emergent}
and neural SfM~\cite{chen2021learning,wang2024vggsfm},
these stages remain computationally costly for long sequences.

\noindent\textbf{Feed-forward 3D reconstruction.}
DUSt3R~\cite{wang2024dust3r} and
MASt3R~\cite{leroy2024grounding} predict pairwise geometry
and require subsequent alignment for multi-view reconstruction.
VGGT~\cite{wang2025vggt} reasons jointly over multiple views,
while CUT3R~\cite{wang2025continuous} enables causal
reconstruction through a persistent scene state.

\noindent\textbf{Guidance through prior information.}
Auxiliary sensor measurements (e.g., depth, calibration, and poses) can reduce geometric ambiguity and provide metric scale. Pow3R~\cite{jang2025pow3r} incorporates optional prior guidance into pairwise predictions, but still relies on post-hoc alignment for multi-view reconstruction. MapAnything~\cite{keetha2026mapanythinguniversalfeedforwardmetric} supports flexible multimodal inputs without a separate alignment stage; however, its joint multi-view attention scales quadratically with token count, severely limiting sequence horizons under a fixed compute budget.

Existing prior-guided models are primarily evaluated on clean, complete measurements. Robust3R
focuses on recurrent reconstruction under corrupted and mismatched geometric
priors, RGB dropout, and increasing sequence lengths. A dedicated depth
encoder supplies observation tokens during RGB outages, while interleaved
feedback conditions geometric priors on the evolving observation and scene
state before decoder injection.

\section{Method}

\textbf{Overview.}

Robust3R reconstructs a scene from a sequence of multimodal frames
$\{\mathcal{V}_i\}_{i=1}^{N}$. At step $i$, the model receives

\begin{equation}
    \mathcal{V}_i = \left(I_i, D_i, K_i, P_i,
    a_i^{I}, a_i^{D}, a_i^{K}, a_i^{P}\right),
\end{equation}

where $I_i \in \mathbb{R}^{3\times H\times W}$ is an RGB image,
$D_i \in \mathbb{R}^{H\times W}$ is a possibly sparse depth map,
$K_i \in \mathbb{R}^{3\times3}$ contains camera intrinsics, and
$P_i\in\mathrm{SE}(3)$ is a camera-to-world pose. The binary variables $a_i^m$ indicate whether modality $m\in\{I,D,K,P\}$ is available, distinguishing absence from a valid zero-valued measurement. Availability can vary independently by frame.

We distinguish a \emph{visual observation}, which supplies the tokens processed
by the recurrent backbone, from a \emph{geometric prior}, which conditions
those tokens inside the decoder. RGB is the preferred observation. If RGB is
absent, depth becomes the observation through a dedicated depth encoder.
When RGB and depth are both present, RGB supplies the observation tokens, and
depth remains available as a geometric prior. Pose and intrinsics are always
treated as optional priors. Our primary setting requires at least RGB or a
depth map with one valid measurement at each step.

Frames are processed causally. Given $\mathcal{V}_i$ and the persistent scene
state $S_{i-1}$, Robust3R predicts a pointmap in the current camera frame, a
pointmap in the first-view reference frame, their confidence maps, and the
camera pose. The full sequence is reconstructed in one recurrent pass, without per-scene optimization or global alignment.

\subsection{Recurrent Reconstruction Backbone}

We build on the recurrent formulation of CUT3R~\cite{wang2025continuous}.
For an RGB observation, a Vision Transformer encoder $E^I$ produces spatial
tokens $F_i^I=E^I(I_i)$. A pose token $z_i$ and the observation tokens interact
with the persistent state through the paired state and observation decoder
streams. We write one recurrent step abstractly as

\begin{equation}
    \left(F_i',z_i',\widetilde{S}_i\right)
    = \mathcal{D}\!\left(F_i,z_i,S_{i-1}\right),
\end{equation}

where $F_i$ denotes the active observation tokens and
$\mathcal{D}$ the coupled decoder. Robust3R extends
the RGB-only backbone with depth observations,
geometric-prior streams, and observation-dependent
state updates. Its fixed-size persistent state supports
incremental inference beyond training sequence lengths.

\begin{figure*}[t]
    \centering
    \includegraphics[width=0.80\linewidth]{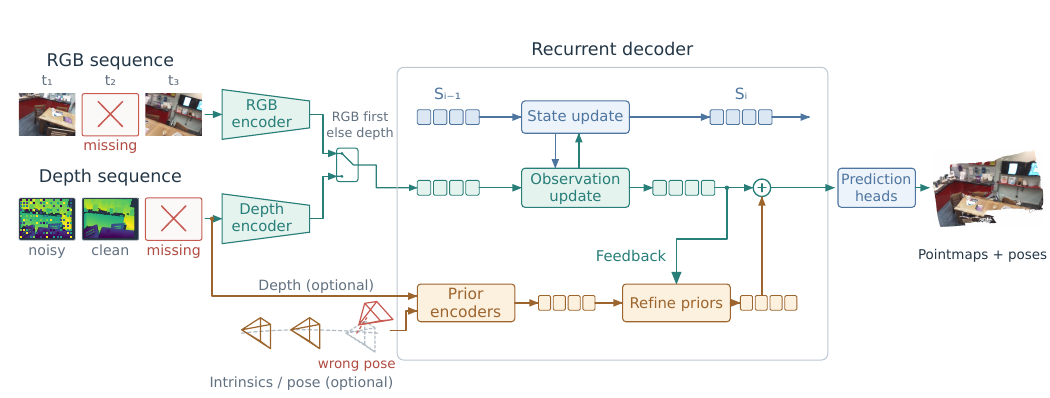}
    \caption{
        Overview of Robust3R. RGB or depth provides observation
        tokens to the recurrent decoder. After each of the first
        four decoder blocks, state-conditioned observation
        features refine geometric priors before zero-initialized
        residual injection.
    }
    \label{fig:architecture}
\end{figure*}

\subsection{Observation Encoding under RGB Dropout}

\paragraph{RGB observations.}
When $a_i^I=1$, we use the pretrained RGB encoder and add a learned RGB
modality embedding to its output tokens. Depth, when also available, remains
available to the geometric-prior path described below.

\paragraph{Depth normalization.}
When RGB is absent, and depth is available, a dedicated depth encoder supplies
the observation tokens. Let $M_i(u)$ denote whether pixel $u$ contains a
positive finite depth measurement, and let
$\Omega_i^D=\{u\mid M_i(u)=1\}$. For a nonempty valid set, we compute

\begin{equation}
    s_i^D =
    \frac{1}{|\Omega_i^D|}\sum_{u\in\Omega_i^D}D_i(u),
\end{equation}

and form a scale-normalized, logarithmically compressed depth map

\begin{equation}
    \overline{D}_i(u)=
    M_i(u)\log\!\left(1+\frac{D_i(u)}{s_i^D}\right).
    \label{eq:depth-normalization}
\end{equation}

Invalid pixels are set to zero and remain explicitly identified by $M_i$.
If $\Omega_i^D$ is empty, the implementation sets $s_i^D=1$ and returns an
all-zero depth representation and validity mask; such a frame cannot serve as
the sole visual observation. This representation exposes relative scene
geometry while reducing sensitivity to large depth ranges and arbitrary global
scale.

\paragraph{Depth observation tokens.}
For pixel $u=(u_x,u_y)$, let $\widetilde{u}=(u_x,u_y,1)^\top$. If intrinsics
are available, we construct the local ray

\begin{equation}
    r_i(u)=\frac{K_i^{-1}\widetilde{u}}
    {\lVert K_i^{-1}\widetilde{u}\rVert_2}.
\end{equation}

When intrinsics are missing, $r_i$ is instead generated by a learned pinhole
model. Its focal lengths are positive learned multiples of the larger image
dimension, and its principal-point offsets are learned relative to the image
width and height. Writing $r_{i,z}$ for the ray's third component, the
normalized local pointmap is

\begin{equation}
    Q_i^D(u)=\overline{D}_i(u)\frac{r_i(u)}{r_{i,z}(u)}.
\end{equation}

The depth encoder receives $Q_i^D$, the validity mask,
and two spatially constant channels containing
$\log s_i^D$ and a scale-known indicator, both zero
when metric scale is unknown. A patch embedding and
a 12-layer ViT, initialized from the corresponding
pretrained RGB encoder layers, map this six-channel
representation to the RGB token layout. A learned
depth modality embedding identifies its origin.

\subsection{Geometric-Prior Encoding}

Separate lightweight prior streams preserve
modality-specific structure and availability.

\paragraph{Intrinsics and pose priors.}
Camera intrinsics are encoded as a dense field of normalized local ray
directions $r_i(u)$. We write the first-view-relative pose as
$\overline{P}_i=[R_i\mid t_i]$. Rotation is encoded with its continuous 6D
representation. Translation is decomposed into
direction and scale,

\begin{equation}
    \widehat{t}_i=\frac{t_i}{\lVert t_i\rVert_2}, \qquad
    \sigma_i^P=\left(\log\lVert t_i\rVert_2,b_i^P\right),
\end{equation}

where $b_i^P\in\{0,1\}$ records whether the translation magnitude is known in
metric units. For the zero-baseline anchor view, the direction and log
magnitude are set to zero, and the magnitude is marked unknown. Rotation,
translation direction, and scale are mapped into prior tokens by separate
MLPs. Separating direction from magnitude prevents an unknown scale from being
silently interpreted as a metric displacement.

When pose and intrinsics are jointly available, we additionally construct a
Pl\"ucker ray representation. Its direction and moment are

\begin{equation}
    d_i(u)=R_i r_i(u), \qquad
    m_i(u)=\widehat{t}_i\times d_i(u).
\end{equation}

The six-channel field $[d_i;m_i]$ couples camera orientation, position, and
pixel geometry and complements the separate streams by representing their
joint camera-ray geometry. Translation magnitude is supplied through a
separate scale token instead of being embedded in the Pl\"ucker moment. In the
implemented architecture, each spatial prior stream has width 256 and is
processed by its own four-layer transformer stack. If a prior is absent, a
learned modality-specific missing token replaces its representation before
residual adaptation, allowing the decoder to distinguish absence from a
numerical zero.

\paragraph{Depth prior.}
Depth is normalized as in Eq.~\eqref{eq:depth-normalization} and converted to a
local pointmap using either the supplied intrinsics or the learned pinhole
fallback. The pointmap and validity mask are patch-embedded to form spatial
depth-prior tokens. The removed mean depth is encoded separately as
$(\log s_i^D,b_i^D)$, where $b_i^D\in\{0,1\}$ indicates whether the frame has a
valid depth whose metric scale is known. When the scale is unknown, both the log
scale value and its indicator are zero. This separation lets the spatial
stream describe shape without discarding reliable scale information.

\subsection{Interleaved Evidence-to-Prior Feedback}

Geometric priors complement observational evidence, but
their usefulness depends on how they are integrated.
Robust3R refines spatial prior representations using
state-conditioned observation features before injection,
supporting effective integration of both accurate and
unreliable priors without explicit reliability estimation.

At each interleaved stage, observation features first interact with scene
memory, then refine the prior features, which are injected back into the
observation stream.

Let $x_i^\ell$ be the observation tokens after the recurrent decoder block $\ell$;
these tokens have already interacted with the persistent scene state. Let
$p_{i,m}^{\ell-1}$ denote the tokens of prior stream $m$, with
$m\in\mathcal{M}_{\mathrm{fb}}=\{D,K,R,t,\mathcal{L}\}$ and $\mathcal{L}$
denoting the Pl\"ucker stream. The interleaved update is

\begin{equation}
    p_{i,m}^{\ell} = T_m^{\ell}\!\left(
    A_m^{\ell}\!\left[
    p_{i,m}^{\ell-1};
    B_m^{\ell}\!\left(\operatorname{LN}(x_i^{\ell})\right)
    \right]\right),
    \label{eq:prior-feedback}
\end{equation}

where $B_m^\ell$ is a learned linear projection from decoder width to prior
width, square brackets denote channel-wise concatenation, $A_m^\ell$ projects
the concatenated tokens back to prior width, and $T_m^\ell$ is the next
modality-specific transformer block.

After refinement, each prior is projected to the decoder width and passed
through its own zero-initialized $1\times1$ residual adapter
$Z_m^{\ell}$. The observation stream is updated as

\begin{equation}
    x_i^{\ell}\leftarrow x_i^{\ell}
    +\sum_{m\in\mathcal{M}_{\mathrm{inj}}}
    Z_m^{\ell}\!\left(U_m p_{i,m}^{\ell}\right),
    \label{eq:prior-injection}
\end{equation}

where $U_m$ is a learned up-projection from prior width to decoder width and
$Z_m^\ell$ is the modality- and layer-specific residual adapter. The set
$\mathcal{M}_{\mathrm{inj}}=\mathcal{M}_{\mathrm{fb}}\cup\{s_D,s_P\}$ also
includes the separately encoded depth- and pose-scale tokens. These two global
scale streams are injected residually but do not undergo the spatial feedback
update in Eq.~\eqref{eq:prior-feedback}.

We apply Eqs.~\eqref{eq:prior-feedback}--%
\eqref{eq:prior-injection} after each of the first four
decoder blocks. Zero-initialized adapters initially
contribute no residual signal, allowing the model to
learn prior integration during training. Feedback
originates from either RGB or depth observations,
conditioned on the recurrent state.

\subsection{Training Objective}

Following CUT3R~\cite{wang2025continuous}, we supervise the predicted
self-view and reference-frame pointmaps, confidences, and camera poses.
Let $e_k(u)$ denote the reconstruction error at valid pixel
$u\in\Omega_k$, where $k$ indexes the self-view and reference-frame pointmap predictions
across the training sequence. With
$\widehat{C}_k=1+\exp(c_k)$, the reconstruction loss is

\begin{equation}
\mathcal{L}_{\mathrm{conf}}
=
\sum_{k\in\mathcal{T}}
\sum_{u\in\Omega_k}
\left[
\widehat{C}_k(u)e_k(u)
-
\alpha\log\widehat{C}_k(u)
\right].
\end{equation}

For valid poses, $\mathcal{L}_{\mathrm{pose}}$ is the mean Euclidean error
of normalized translations and standardized quaternions. The final objective is

\begin{equation}
\mathcal{L}
=
\mathcal{L}_{\mathrm{conf}}
+\lambda \mathcal{L}_{\mathrm{pose}}
\end{equation}

\subsection{Training Strategy}

We train a single model across modality combinations using
random modality dropout and clean, noisy, sparse, and
incorrect geometric priors. Depth and pose are perturbed
with Gaussian noise, and depth sparsification retains
5--40\% of measurements.

Training progresses through 4-, 16-, and 64-view sequences,
initially adapting the new depth and prior modules before
increasing the temporal horizon. We train on indoor,
object-centric, and outdoor datasets, detailed in the
supplementary material.

\section{Experiments}

\begin{table}[!htbp]
    \centering
    \small
    \setlength{\tabcolsep}{4pt}

    \begin{tabular}{@{}lccc@{}}
        \toprule
        Perturbation & Mild & Medium & Strong \\
        \midrule
        Depth scale bias & 0--3 & 3--7 & 7--10 \\
        Depth noise & 1--2 & 3--5 & 5--8 \\
        Depth pixel dropout & 2--5 & 5--10 & 10--20 \\
        Depth outlier rate & 0--1 & 1--2 & 2--5 \\
        Rotation ($^\circ$) & 1--3 & 3--5 & 5--10 \\
        Translation & 2--5 & 5--10 & 10--20 \\
        Focal length & 1--3 & 3--5 & 5--10 \\
        Principal point & 0.5--1 & 1--2 & 2--4 \\
        \bottomrule
    \end{tabular}
    \normalsize
    \caption{Prior corruption magnitudes. All ranges are percentages
    except rotation. Depth noise is relative Gaussian standard deviation.}
    \label{tab:corruption_protocol}
\end{table}

\begin{table*}[!t]
    \centering
    \small
    \setlength{\tabcolsep}{4.0pt}

    \begin{tabular}{lccc|cccc}
        \toprule
        & \multicolumn{3}{c|}{Input}
        & \multicolumn{4}{c}{Chamfer $\downarrow$} \\
        \cmidrule(lr){2-4}
        \cmidrule(lr){5-8}

        Method
        & R
        & D
        & Cam
        & Clean
        & Mild
        & Medium
        & Strong \\
        \midrule

        CUT3R
        & $\checkmark$
        &
        &
        & 0.052
        & --
        & --
        & -- \\

        \addlinespace[3pt]
        \midrule

        MapAnything
        & $\checkmark$
        &
        &
        & 0.073
        & --
        & --
        & -- \\

        &
        & $\checkmark$
        &
        & 0.079
        & --
        & --
        & -- \\

        & $\checkmark$
        & $\checkmark$
        &
        & 0.027
        & 0.027 \textbf{(+0\%)}
        & \moderatedeg{0.033 (+22\%)}
        & \strongdeg{0.045 (+67\%)} \\

        & $\checkmark$
        &
        & $\checkmark$
        & 0.074
        & 0.074 \textbf{(+0\%)}
        & 0.078 (+5\%)
        & \strongdeg{0.100 (+36\%)} \\

        & $\checkmark$
        & $\checkmark$
        & $\checkmark$
        & 0.024
        & \moderatedeg{0.026 (+7\%)}
        & \strongdeg{0.050 (+103\%)}
        & \strongdeg{0.104 (+326\%)} \\

        \addlinespace[3pt]
        \midrule

        Pow3R
        & $\checkmark$
        &
        &
        & 0.067
        & --
        & --
        & -- \\

        &
        & $\checkmark$
        &
        & 0.036
        & --
        & --
        & -- \\

        & $\checkmark$
        & $\checkmark$
        &
        & 0.018
        & 0.019 (+5\%)
        & \moderatedeg{0.022 (+24\%)}
        & \strongdeg{0.025 (+40\%)} \\

        & $\checkmark$
        &
        & $\checkmark$
        & 0.068
        & 0.068 \textbf{(+0\%)}
        & \strongdeg{0.096 (+42\%)}
        & \strongdeg{0.174 (+157\%)} \\

        & $\checkmark$
        & $\checkmark$
        & $\checkmark$
        & 0.017
        & 0.017 \textbf{(+0\%)}
        & \strongdeg{0.026 (+50\%)}
        & \strongdeg{0.155 (+815\%)} \\

        \addlinespace[3pt]
        \midrule

        Robust3R(Ours)
        & $\checkmark$
        &
        &
        & 0.048
        & --
        & --
        & -- \\

        &
        & $\checkmark$
        &
        & 0.025
        & --
        & --
        & -- \\

        & $\checkmark$
        & $\checkmark$
        &
        & 0.020
        & 0.019 \textbf{(+0\%)}
        & 0.020 \textbf{(+0\%)}
        & 0.020 \textbf{(+2\%)} \\

        & $\checkmark$
        &
        & $\checkmark$
        & 0.051
        & 0.051 \textbf{(+0\%)}
        & 0.051 \textbf{(+0\%)}
        & 0.053 \textbf{(+3\%)} \\

        & $\checkmark$
        & $\checkmark$
        & $\checkmark$
        & 0.022
        & 0.022 \textbf{(+0\%)}
        & 0.023 \textbf{(+3\%)}
        & \moderatedeg{0.023 \textbf{(+6\%)}} \\

        \bottomrule
    \end{tabular}

    \caption{
        Robustness to corrupted geometric priors on nRGBD.
        R: RGB; D: depth; Cam: pose/intrinsics.
        CD (m) and relative degradation (\%) are reported.
        Yellow indicates degradation in $(5,25]\%$ and red
        above 25\%. Bold denotes the least degradation.
    }
    \label{tab:metrics_3d}
\end{table*}

\begin{table}[!htbp]
    \centering
    \small
    \setlength{\tabcolsep}{3pt}
    \begin{tabular}{@{}lccc@{}}
        \toprule
        Method & All RGB+D & 2-on/2-off & Mid. 50\% \\
        \midrule
        MapAnything
        & \textbf{0.1177} & 0.4932 & 0.8378 \\
        Pow3R
        & \underline{0.1240} & 1.4396 & 3.6584 \\
        Robust3R
        & 0.1302 & \textbf{0.2745} & \textbf{0.3670} \\
        \bottomrule
    \end{tabular}
    \caption{
        Chamfer distance (m) under intermittent RGB
        dropout on ScanNet. Depth remains available
        throughout; camera priors are absent.
    }
    \label{tab:rgb_dropout}
\end{table}

\begin{table*}[!t]
    \centering
    \small
    \setlength{\tabcolsep}{4pt}

    \begin{tabular}{@{}lcccccccc@{}}
        \toprule
        & \multicolumn{2}{c}{RGB}
        & \multicolumn{2}{c}{RGB+D}
        & \multicolumn{2}{c}{RGB+Cam}
        & \multicolumn{2}{c}{RGB+D+Cam} \\
        \cmidrule(lr){2-3}
        \cmidrule(lr){4-5}
        \cmidrule(lr){6-7}
        \cmidrule(lr){8-9}

        Method
        & Abs Rel $\downarrow$ & $\delta_1$ $\uparrow$
        & Abs Rel $\downarrow$ & $\delta_1$ $\uparrow$
        & Abs Rel $\downarrow$ & $\delta_1$ $\uparrow$
        & Abs Rel $\downarrow$ & $\delta_1$ $\uparrow$ \\
        \midrule

        \multicolumn{9}{c}{TUM} \\

        MapAnything
        & \underline{0.297} & \underline{0.432}
        & \underline{0.301} & \underline{0.485}
        & \underline{0.355} & \underline{0.196}
        & \underline{0.322} & \underline{0.447} \\

        Pow3R
        & 0.815 & 0.000
        & 0.868 & 0.000
        & 0.808 & 0.000
        & 0.868 & 0.000 \\

        Pow3R-SA$^\dagger$
        & 0.163 & 0.800
        & 0.141 & 0.802
        & 0.157 & 0.810
        & 0.140 & 0.801 \\

        Robust3R
        & \textbf{0.153} & \textbf{0.770}
        & \textbf{0.126} & \textbf{0.865}
        & \textbf{0.141} & \textbf{0.796}
        & \textbf{0.113} & \textbf{0.883} \\

        \midrule
        \multicolumn{9}{c}{Bonn} \\

        MapAnything
        & \underline{0.562} & \underline{0.002}
        & \underline{0.140} & \underline{0.925}
        & \underline{0.365} & \underline{0.244}
        & \underline{0.137} & \underline{0.923} \\

        Pow3R
        & 0.750 & 0.000
        & 0.747 & 0.000
        & 0.743 & 0.000
        & 0.744 & 0.000 \\

        Pow3R-SA$^\dagger$
        & 0.044 & 0.989
        & 0.062 & 0.989
        & 0.046 & 0.986
        & 0.056 & 0.990 \\

        Robust3R
        & \textbf{0.060} & \textbf{0.984}
        & \textbf{0.070} & \textbf{0.962}
        & \textbf{0.057} & \textbf{0.972}
        & \textbf{0.053} & \textbf{0.985} \\

        \bottomrule
    \end{tabular}

    \caption{
        Depth estimation and refinement on TUM and Bonn.
        D denotes depth and Cam denotes pose/intrinsics.
        Input DAv2 Abs Rel is 0.343 on TUM and 0.146 on Bonn.
        $^\dagger$Pow3R-SA uses ground-truth scale alignment
        and is excluded from ranking.
        Bold and underline denote the best and second-best
        standard methods.
    }
    \label{tab:tum_bonn_depth_clean}
\end{table*}

\begin{table}[!htbp]
    \centering
    \small
    \setlength{\tabcolsep}{3.5pt}

    \begin{tabular}{@{}lcc|cc@{}}
        \toprule
        & \multicolumn{2}{c|}{7Scenes}
        & \multicolumn{2}{c}{nRGBD subset} \\
        \cmidrule(lr){2-3}\cmidrule(lr){4-5}
        Variant & Clean & Strong & Clean & Strong \\
        \midrule
        Linear fusion & 0.031 & 0.033 & 0.038 & 0.039 \\
        No feedback & 0.026 & 0.027 & 0.036 & 0.034 \\
        Full Robust3R & \textbf{0.020} & \textbf{0.021}
        & \textbf{0.030} & \textbf{0.028} \\

        \bottomrule
    \end{tabular}
    \normalsize
    \caption{Controlled ablation of prior integration mechanisms.
    CD (m, lower is better) for 224px models trained under
    identical conditions. Clean and strong use RGB with
    all geometric priors.}
    \label{tab:architecture_ablation}
\end{table}

\paragraph{Baselines and benchmark.}
We compare Robust3R with CUT3R~\cite{wang2025continuous},
Pow3R~\cite{jang2025pow3r}, and MapAnything~\cite{keetha2026mapanythinguniversalfeedforwardmetric}
using official checkpoints on identical test sequences.
CUT3R, Pow3R, and Robust3R use 512-pixel inputs, while MapAnything
uses its closest patch-compatible resolution of 518 pixels.
We evaluate missing RGB, corrupted and incorrectly associated priors,
and sequence lengths from 25 to 500 frames across 7Scenes,
NeuralRGBD, ScanNet, TUM, and Bonn. These comparisons evaluate complete trained systems; controlled ablations examine the contribution of the proposed architecture.

\subsection{Implementation Details}

We initialize Robust3R from pretrained CUT3R and the
12-layer depth encoder (width 768) from the corresponding
RGB encoder blocks. We train using AdamW with a learning
rate of $10^{-6}$ for 60 epochs.

\subsection{3D Reconstruction}

\begin{figure}[!htbp]
    \centering
    \includegraphics[
        width=\linewidth
    ]{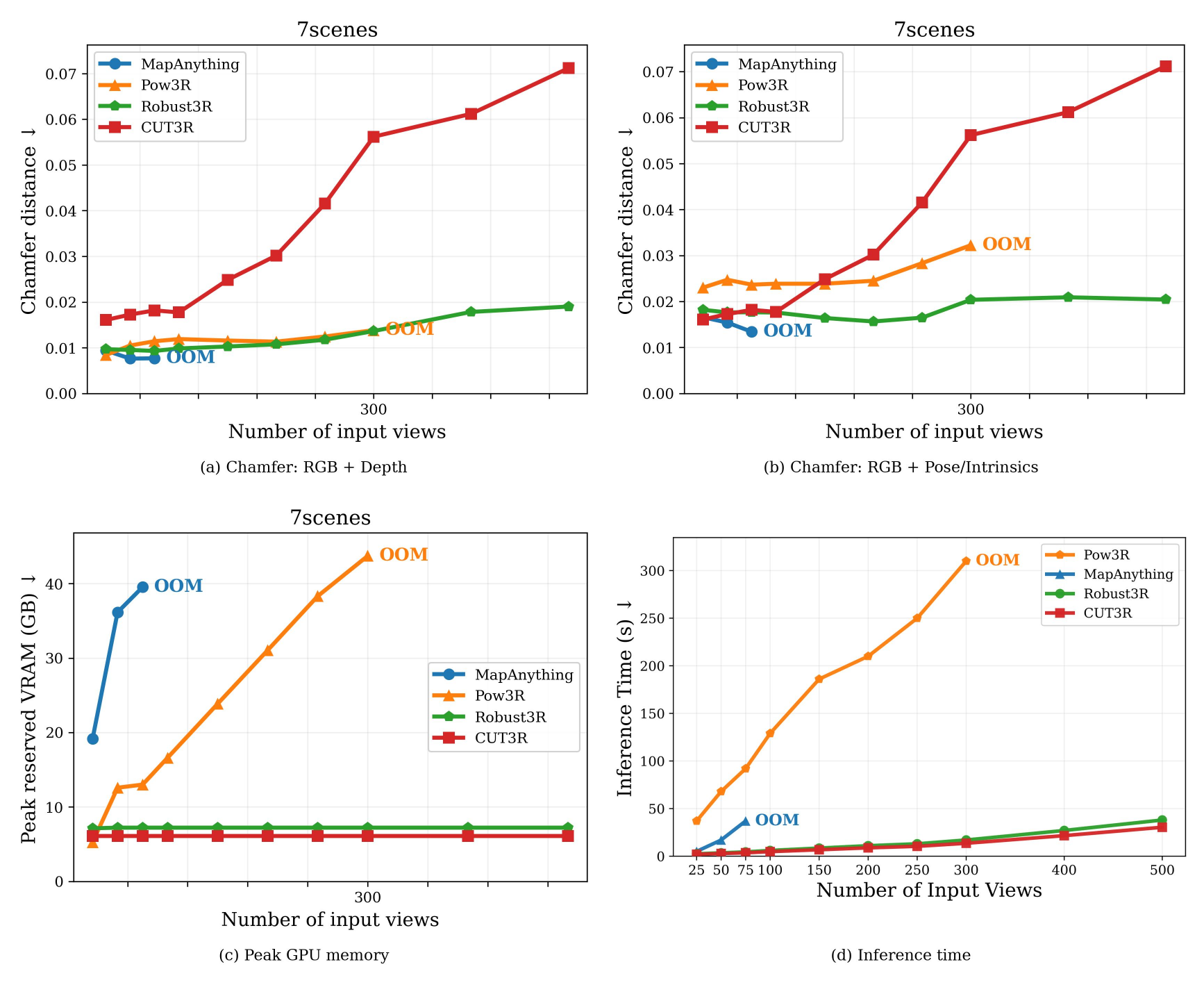}

    \caption{
    Reconstruction accuracy, peak reserved GPU memory,
    and inference time versus sequence length on 7Scenes.
    OOM indicates out-of-memory failure.
    }
    \label{fig:scaling_7scenes}
\end{figure}

We evaluate scene-level reconstruction on \textit{7Scenes} and
\textit{NeuralRGBD} (nRGBD). Chamfer distance (CD) is the mean of
accuracy and completeness distances in metres, averaged equally across
sequences. For scoring only, we remove median depth, match prediction scale
to ground truth, and apply rigid ICP alignment; this alignment is not part of
inference. Depth estimation below instead evaluates native metric outputs.
Table~\ref{tab:metrics_3d} reports clean priors, corrupted priors, and complete
RGB dropout; Figure~\ref{fig:scaling_7scenes} evaluates sequence-length scaling.

\paragraph{Prior corruption protocol.}
RGB stays clean. We evaluate depth-only, camera-only (pose/intrinsics), and joint corruption
using the ranges in Table~\ref{tab:corruption_protocol}. Magnitudes are sampled
uniformly per frame, with random signs for depth scale bias, focal changes,
and principal-point shifts. Translation errors are relative to displacement
from the first camera, whose pose remains unchanged; principal-point shifts
are relative to image width/height. Pose errors are independent perturbations,
not accumulated SLAM drift. Full generation details are supplementary.

\paragraph{Robustness to corrupted priors.}
Table~\ref{tab:metrics_3d} reveals a trade-off between clean-input accuracy
and robustness to prior corruption. Pow3R achieves the lowest CD with clean
joint priors but deteriorates substantially under strong corruption.
Robust3R limits degradation to 3\% under medium corruption and 6\% under strong
corruption, compared with up to 326\% and 815\% for MapAnything and Pow3R under
strong corruption. These results demonstrate the robustness of the system.

On fixed evaluation frames with the main 512px model and no depth guidance, clean pose/intrinsic priors
reduce Sim(3)-aligned ATE from 0.0710 to 0.0307\,m on 7Scenes and from
0.0372 to 0.0214\,m on the nRGBD subset, demonstrating useful camera guidance
despite the limited Chamfer gains; pose-corruption results are supplementary.

\paragraph{Complete RGB dropout.}
When RGB is unavailable, Robust3R uses depth as the primary
observation and achieves a Chamfer distance of 0.025, compared with
0.036 for Pow3R and 0.079 for MapAnything.

For RGB-missing frames, Pow3R and MapAnything receive zero-filled RGB images
with priors retained; the first view remains the reference.

\paragraph{Intermittent RGB dropout.}

\begin{figure*}[!t]
    \centering
    \setlength{\tabcolsep}{1.5pt}
    \renewcommand{\arraystretch}{1.0}

    \newcommand{\dropimg}[1]{%
        \includegraphics[
            width=\linewidth,
            height=2.1cm,
            keepaspectratio
        ]{#1}%
    }

    \begin{tabular}{@{}
        >{\centering\arraybackslash}m{0.14\textwidth}
        >{\centering\arraybackslash}m{0.27\textwidth}
        >{\centering\arraybackslash}m{0.27\textwidth}
        >{\centering\arraybackslash}m{0.27\textwidth}
    @{}}
        &
        \textbf{MapAnything} &
        \textbf{Pow3R} &
        \textbf{Robust3R}
        \\

        \textbf{All RGB+D}
        &
        \dropimg{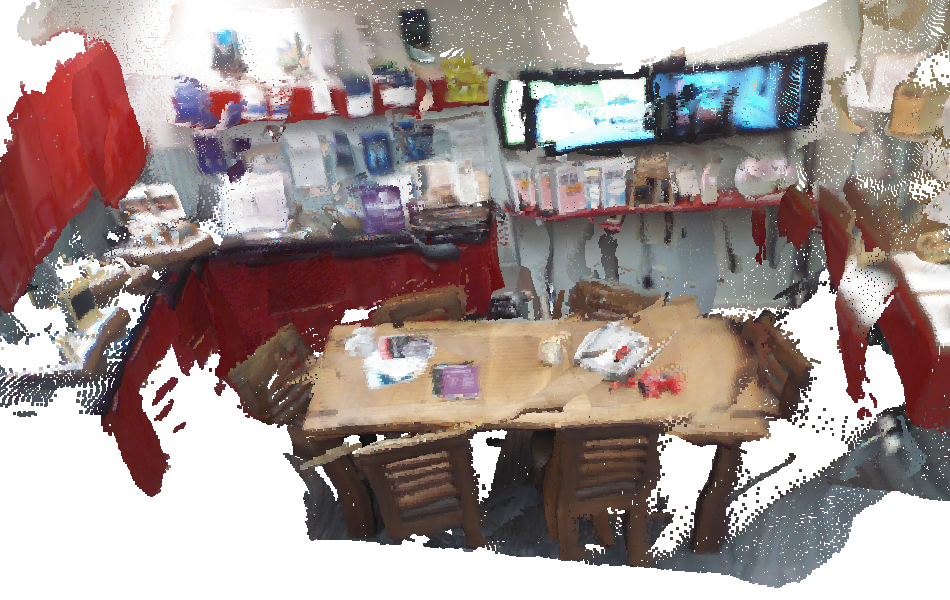}
        &
        \dropimg{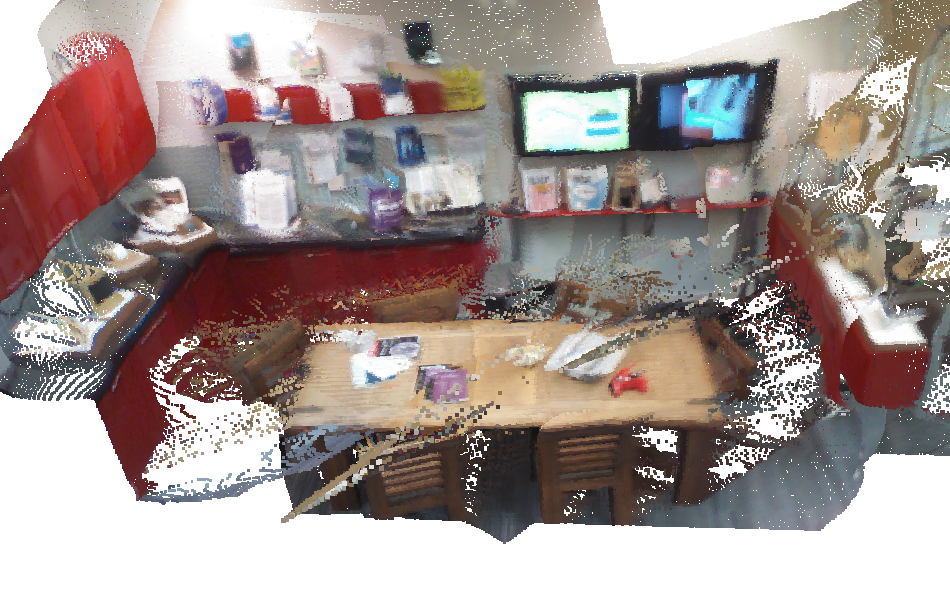}
        &
        \dropimg{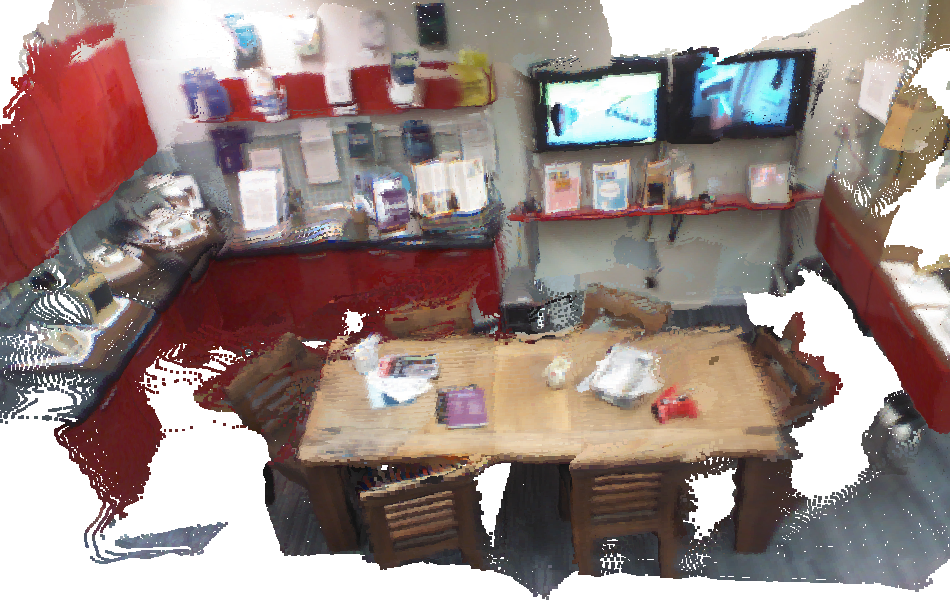}
        \\

        \shortstack{\textbf{2-on/2-off}\\
        \small 2 RGB+D, 2 D}
        &
        \dropimg{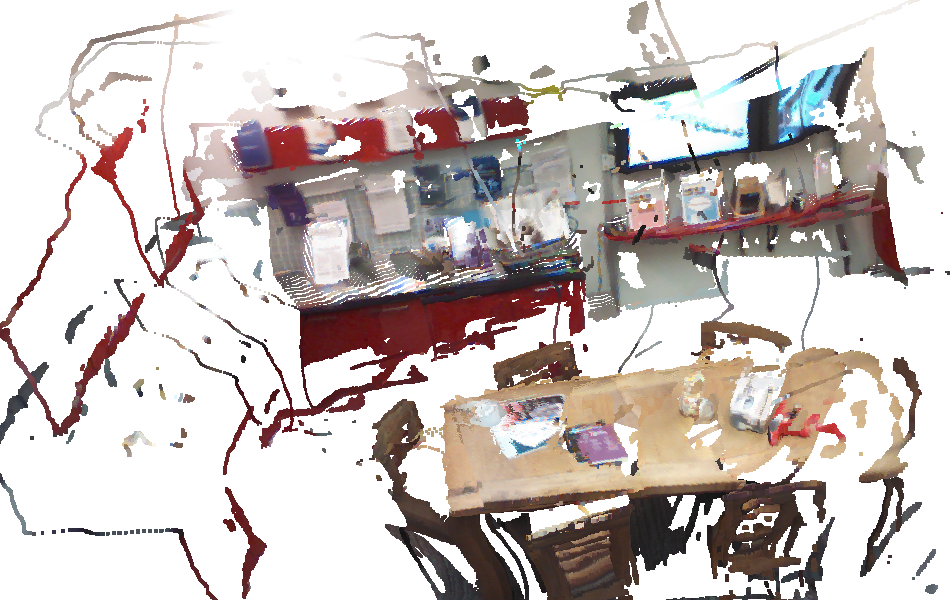}
        &
        \dropimg{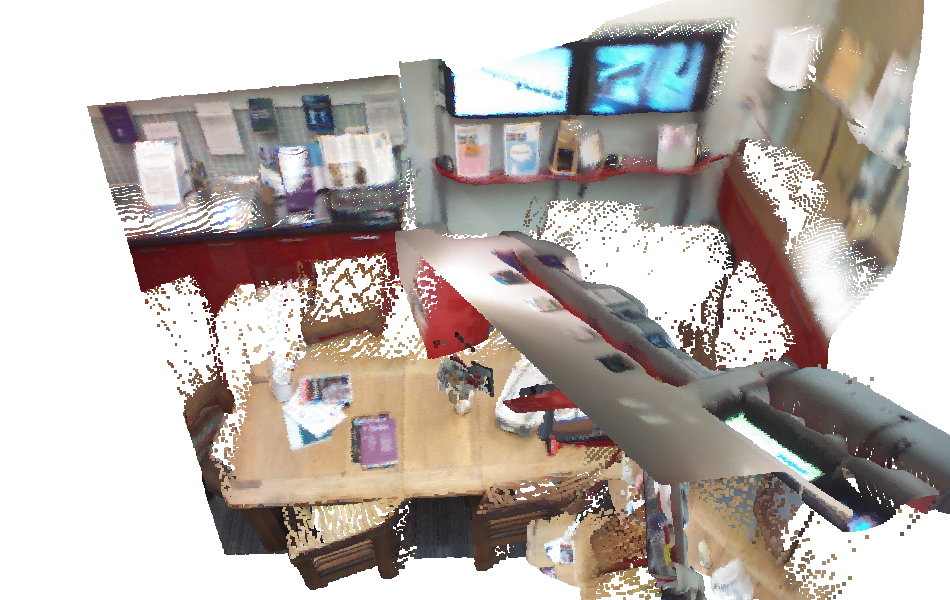}
        &
        \dropimg{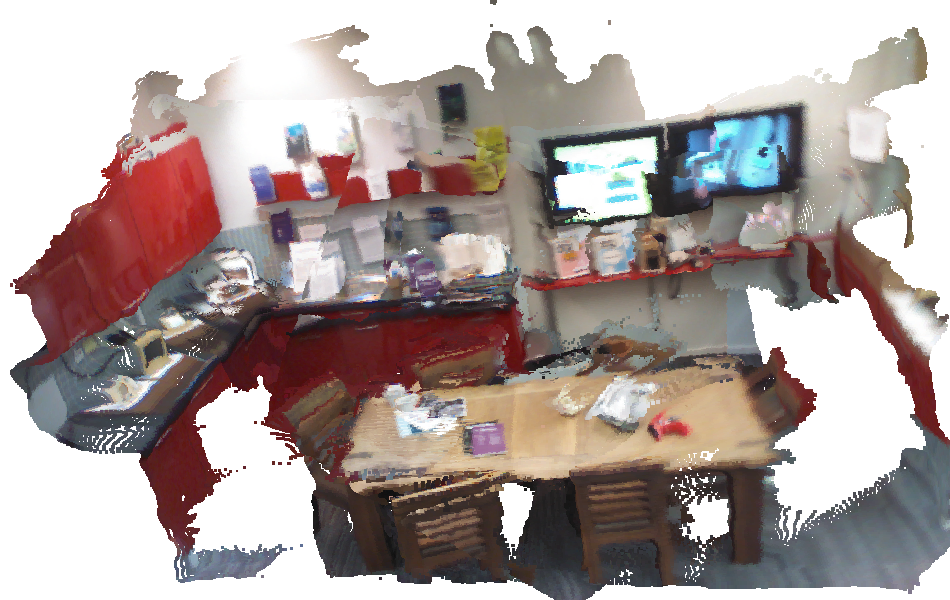}
        \\

        \shortstack{\textbf{Middle 50\%}\\
        \small RGB dropped}
        &
        \dropimg{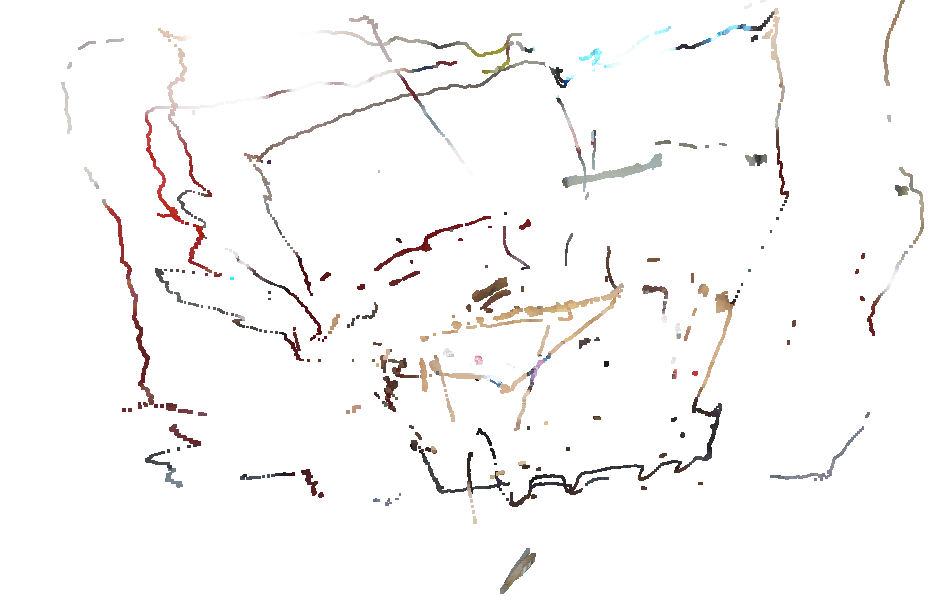}
        &
        \dropimg{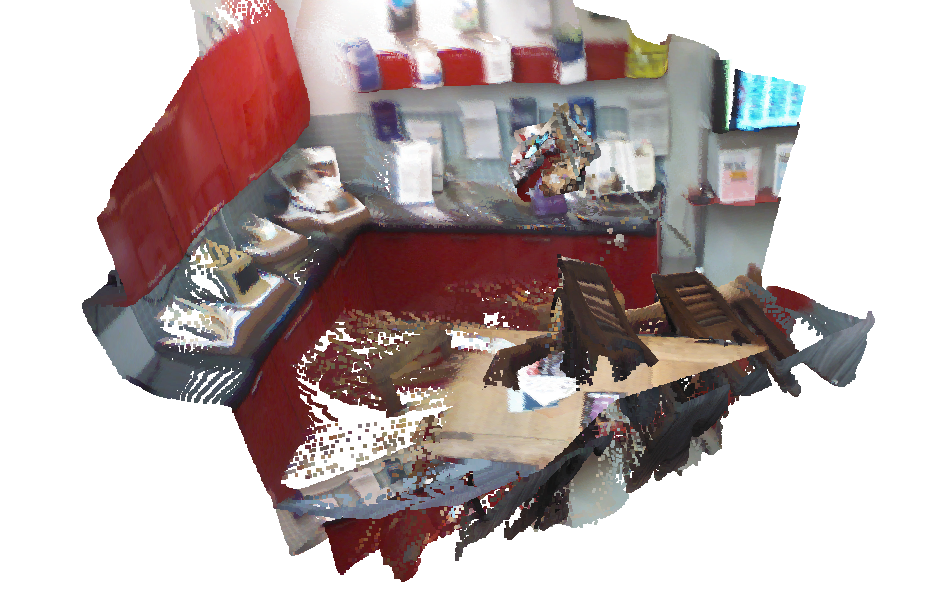}
        &
        \dropimg{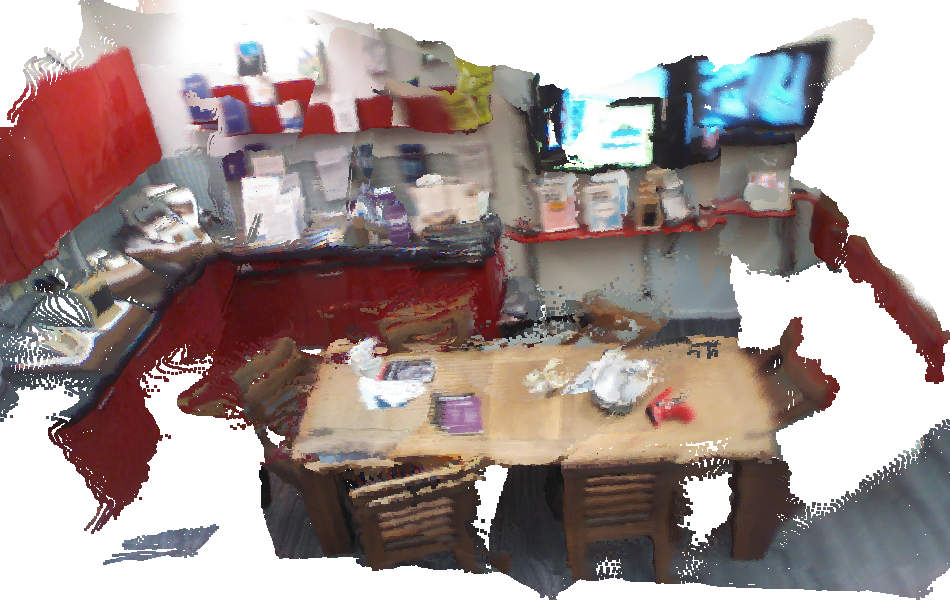}
    \end{tabular}

    \caption{
        Reconstruction under periodic and burst RGB dropout.
        Depth remains available throughout. All methods use
        identical visualization settings.
    }
    \label{fig:rgb_dropout_qualitative}
\end{figure*}

We retain depth throughout the sequence and remove RGB
either periodically (two frames on, two off) or from
the middle 50\% of frames. Despite slightly weaker
clean-input accuracy, Robust3R substantially outperforms
both baselines under dropout (Table~\ref{tab:rgb_dropout}).
During burst dropout, it reduces CD by 56.2\% and 90.0\%
relative to MapAnything and Pow3R, respectively.
Figure~\ref{fig:rgb_dropout_qualitative} illustrates
the resulting reconstruction quality.

\paragraph{Incorrectly associated priors.}
Replacing depth and camera priors with another frame's priors on 25\% of
frames in nRGBD 25-view sequences yields CD of 0.061 for Robust3R, versus 0.216 for MapAnything
and 0.243 for Pow3R; separate depth/camera mismatch results are supplementary.

\paragraph{Scaling with sequence length.}
Figure~\ref{fig:scaling_7scenes} evaluates Chamfer distance, peak
reserved GPU memory, and inference time as the number of input views
increases. MapAnything achieves low Chamfer at short sequence lengths,
but exceeds the available memory at the next evaluated length after
75 views. Pow3R's runtime increases substantially with sequence
length. In contrast, Robust3R maintains nearly constant memory usage
and substantially slower runtime growth while remaining competitive
in reconstruction quality.

\subsection{Depth Refinement with Estimated Priors}

To evaluate robustness beyond synthetic corruptions, we use
depth estimates from Depth Anything V2~\cite{yang2024depthv2}
and camera priors from
pySLAM~\cite{freda2025pyslamopensourcemodularextensible}
on TUM and Bonn. Table~\ref{tab:tum_bonn_depth_clean}
reports Abs Rel and $\delta_1$ without scale or shift
fitting; Pow3R-SA is an up-to-scale diagnostic.

Robust3R achieves the best native metric results across
matched input configurations. Depth guidance reduces
the input Abs Rel from 0.343 to 0.126 on TUM and from
0.146 to 0.070 on Bonn, while adding camera guidance
further reduces it to 0.113 and 0.053, respectively.

\subsection{Qualitative results}

\begin{figure}[!htbp]
    \centering
    \small
    \setlength{\tabcolsep}{2pt}
    \begin{tabular}{@{}ccc@{}}
        & RGB only & \shortstack{RGB + corrupted\\camera} \\
        \rotatebox{90}{MapAnything}
        & \raisebox{-0.5\height}{\includegraphics[width=0.43\linewidth]{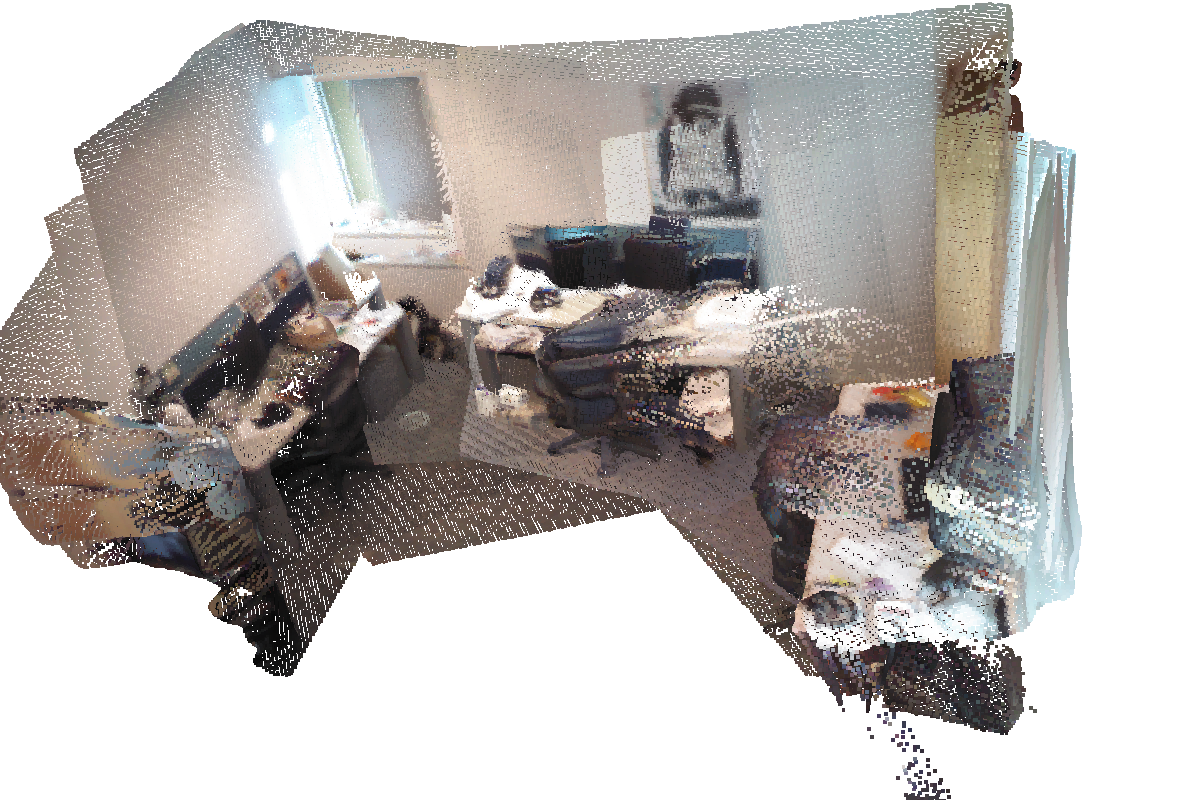}}
        & \raisebox{-0.5\height}{\includegraphics[width=0.43\linewidth]{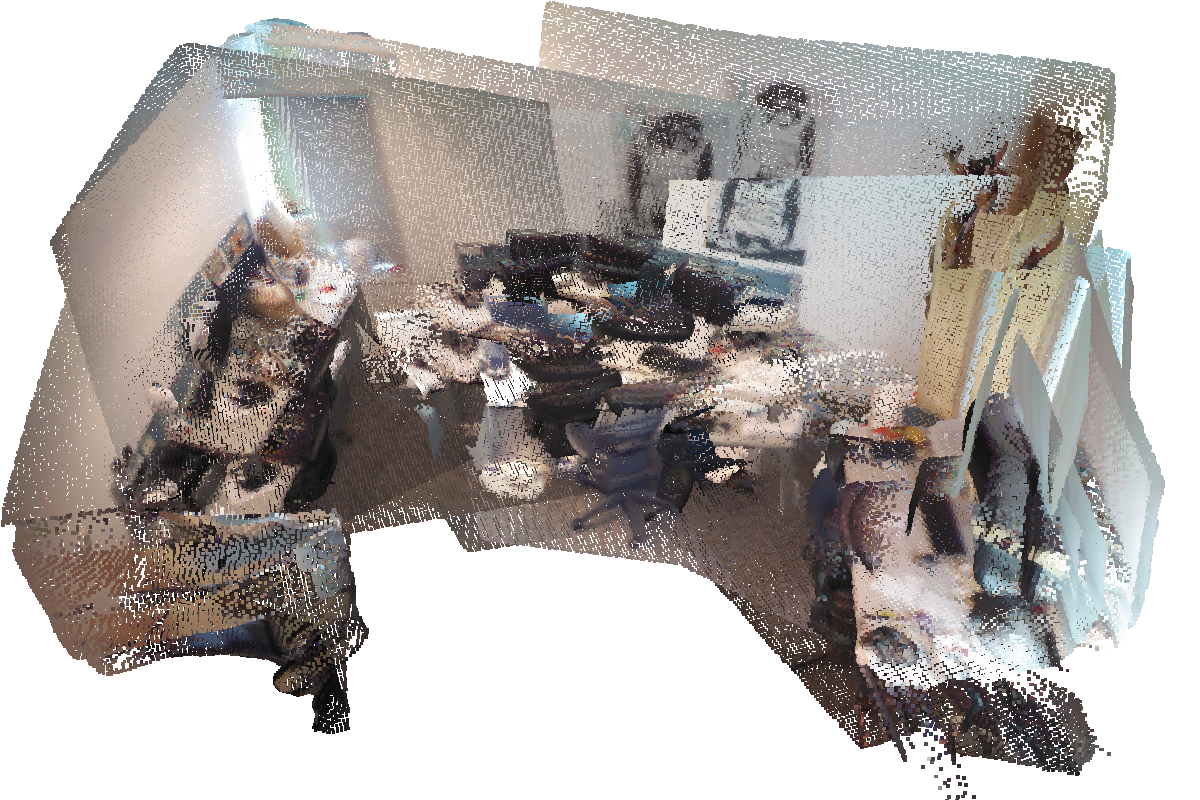}} \\
        \rotatebox{90}{Pow3R}
        & \raisebox{-0.5\height}{\includegraphics[width=0.43\linewidth]{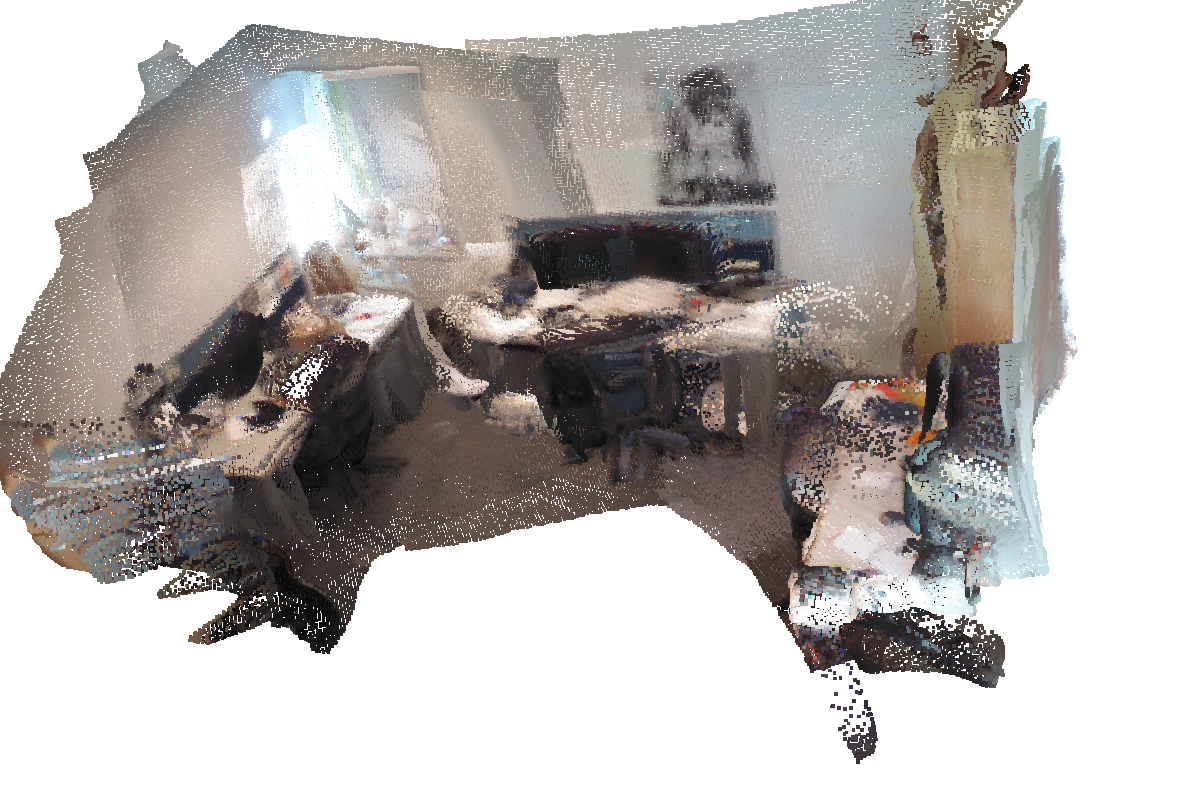}}
        & \raisebox{-0.5\height}{\includegraphics[width=0.43\linewidth]{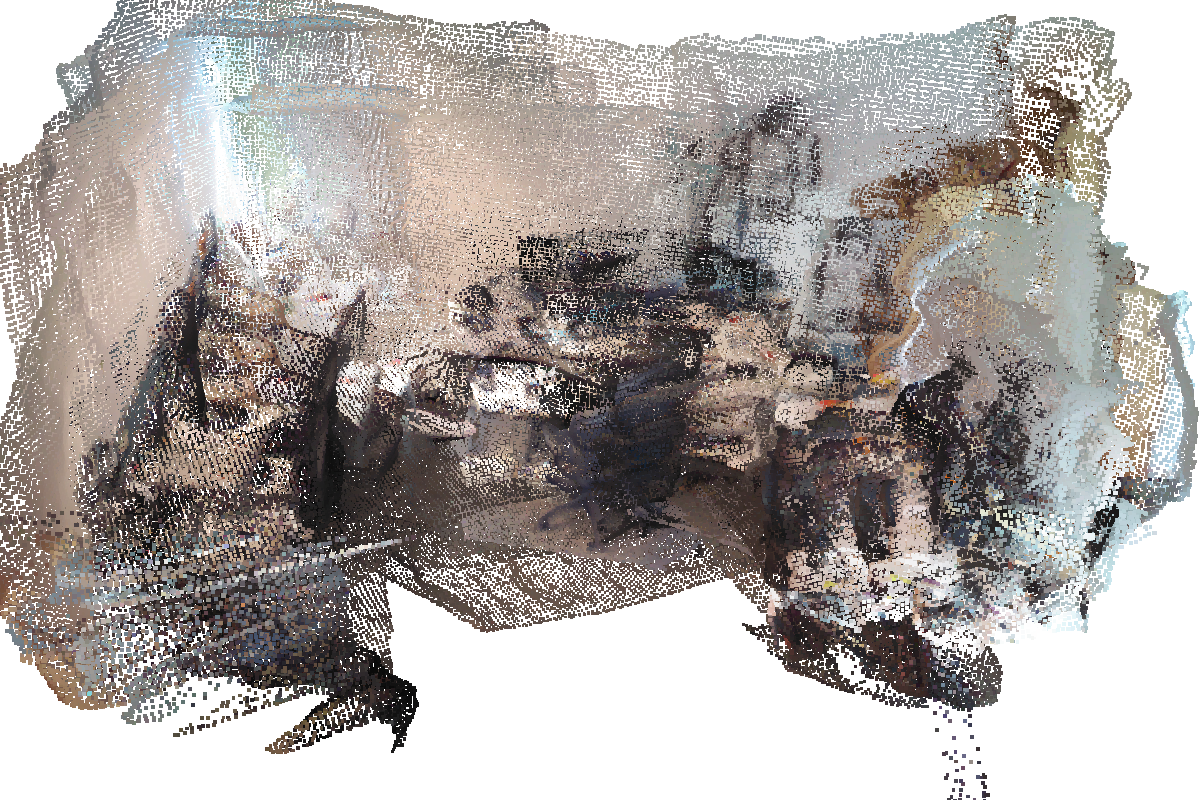}} \\
        \rotatebox{90}{Robust3R}
        & \raisebox{-0.5\height}{\includegraphics[width=0.43\linewidth]{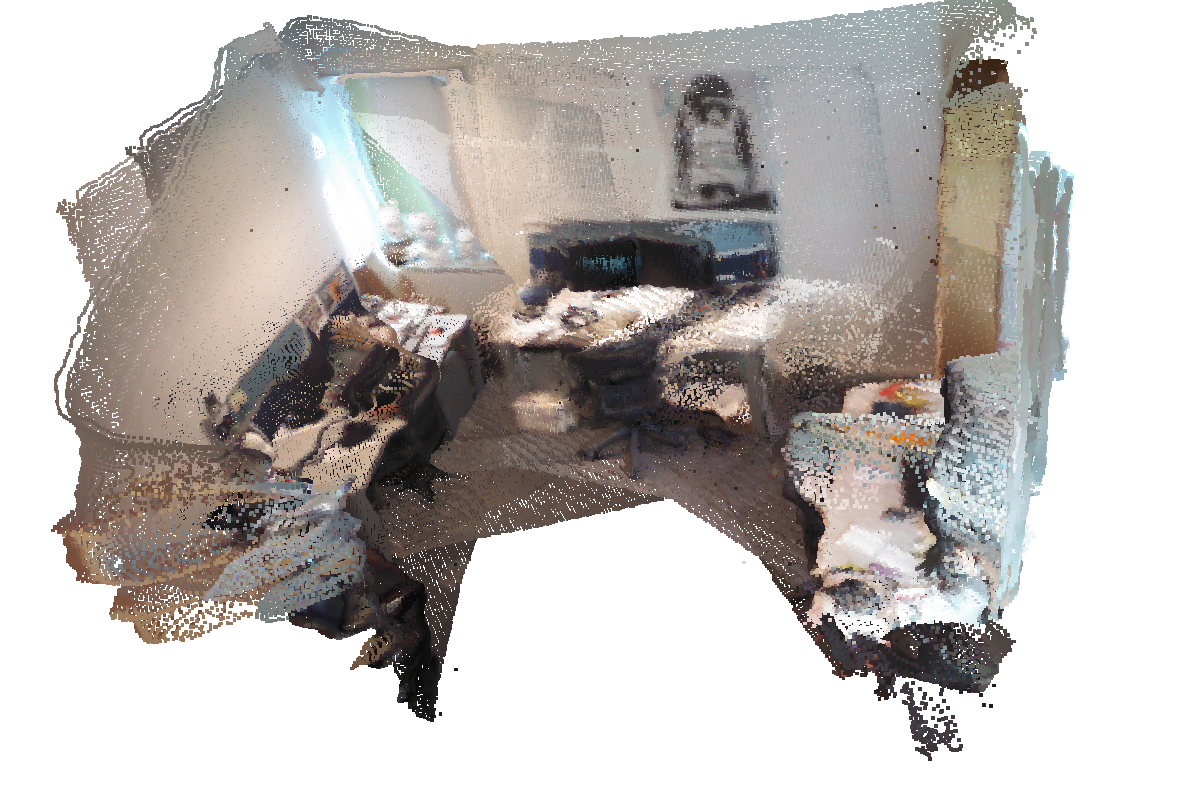}}
        & \raisebox{-0.5\height}{\includegraphics[width=0.43\linewidth]{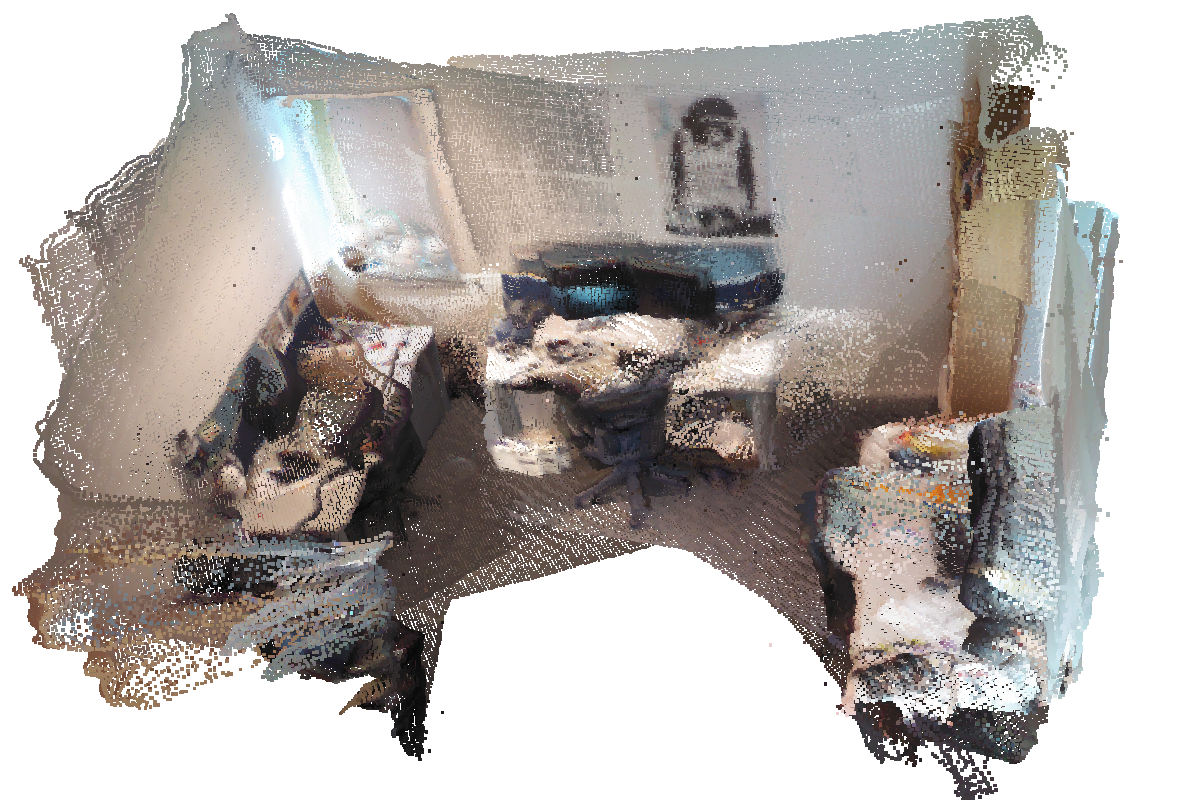}} \\
    \end{tabular}
    \normalsize

    \caption{
    Reconstructions with RGB-only inputs and corrupted
    camera guidance under identical rendering settings.
    Robust3R largely preserves scene geometry.
    }
    \label{fig:qualitative_corrupted_pose}
\end{figure}

Figure~\ref{fig:qualitative_corrupted_pose} illustrates the effect of corrupted camera guidance. While the RGB-only reconstructions exhibit broadly similar scene structure, introducing corrupted priors leads to substantial geometric distortion and fragmentation in Pow3R and noticeable structural changes in MapAnything. In contrast, Robust3R largely preserves its RGB-only geometry, illustrating the stability of its predictions under unreliable camera guidance and complementing the quantitative corruption results.

\subsection{Ablation Study}

We evaluate prior integration using controlled 224px
models initialized from the same CUT3R checkpoint and
trained on Waymo/ScanNet++ with identical data, optimizer,
augmentation, and 50-epoch budget. These runs are distinct
from the main 512px model. Table~\ref{tab:architecture_ablation}
evaluates identical frames on 7Scenes and an nRGBD subset;
RGB remains clean, while strong corruption jointly affects
depth, poses, and intrinsics.

\paragraph{Prior integration.}
Linear fusion retains the modality-specific prior embeddings
and four residual injections but removes prior transformers
and feedback. No feedback retains the prior transformers
and injects their final features, while full Robust3R
interleaves state-conditioned feedback and prior refinement.

Full Robust3R improves accuracy under both clean and
corrupted priors, demonstrating the benefits of the
proposed integration mechanism beyond the shared
corruption augmentation.

Additional ablations of the depth observation encoder are provided in the supplementary material.

\section{Limitations}

Robust3R requires RGB or valid depth at each processed
frame. Without loop closure or global refinement, its
fixed-capacity recurrent state may accumulate drift or
forget earlier scene content over long horizons. The
current formulation supports RGB, depth, pose, and
intrinsic inputs and assumes pinhole camera geometry.

\section{Conclusion}

We presented Robust3R, a recurrent feed-forward model for 3D reconstruction from incomplete and unreliable multimodal sequences. By treating depth as both an alternative observation source and auxiliary geometric guidance, Robust3R accommodates changing sensor availability. Its interleaved evidence-to-prior feedback mechanism conditions geometric priors on the evolving observation and persistent scene state before decoder injection.

Experiments across five datasets demonstrate competitive performance with clean inputs and improved robustness to corrupted and incorrectly associated priors, as well as intermittent and complete RGB dropout. Experiments with estimated depth and camera priors further demonstrate that Robust3R can benefit from imperfect geometric guidance beyond synthetic corruption settings. Furthermore, Robust3R maintains nearly constant inference memory as sequence length increases to 500 frames.

%% file: benchmark-overview.tex
\begin{minipage}{\textwidth}
\centering
\captionof{table}{
Overview of the Robust3R robustness benchmark.
Camera denotes pose and intrinsics.
}
\label{tab:benchmark_overview}
\small
\setlength{\tabcolsep}{4pt}
\renewcommand{\arraystretch}{1.15}
\begin{tabularx}{\linewidth}{@{}
    >{\raggedright\arraybackslash}p{0.17\linewidth}
    >{\raggedright\arraybackslash}p{0.15\linewidth}
    >{\raggedright\arraybackslash}X
    >{\raggedright\arraybackslash}X
    >{\raggedright\arraybackslash}p{0.13\linewidth}
@{}}
\toprule
\textbf{Setting}
& \textbf{Dataset}
& \textbf{Inputs}
& \textbf{Perturbation}
& \textbf{Metrics} \\
\midrule

Clean reconstruction
& 7Scenes
& RGB with optional depth and camera priors
& None
& CD \\
\midrule

Corrupted priors
& NeuralRGBD
& RGB+Depth, RGB+Camera, or RGB+Depth+Camera
& Mild, medium, and strong depth or camera corruption
& CD \\
\midrule

Incorrect association
& NeuralRGBD
& RGB with depth or camera priors
& Priors replaced by measurements from an incorrect frame
on $25\%$ of the sequence
& CD \\
\midrule

RGB dropout
& NeuralRGBD, ScanNet
& Depth with optional camera priors
& Partial, burst, or complete RGB unavailability
& CD \\
\midrule

Estimated real-world priors
& TUM, Bonn
& RGB with Depth Anything V2 depth and SLAM camera estimates
& Natural estimation errors; no synthetic corruption
& Abs Rel, $\delta_1$ \\
\midrule

Trajectory estimation
& NeuralRGBD
& RGB or RGB+Depth
& None
& ATE, RPE-R, RPE-T \\
\midrule

Efficiency and scaling
& 7Scenes
& RGB with depth or camera priors
& Increasing sequence length
& Time, FPS, VRAM \\

\bottomrule
\end{tabularx}
\end{minipage}

%% file: supplementary.tex
\section{Training and Implementation Details}

\paragraph{Datasets.}
We train on a mixture of indoor, object-centric, and outdoor datasets: Waymo
Open~\cite{sun2020scalability}, Co3Dv2~\cite{reizenstein21co3d},
ScanNet~\cite{dai2017scannet}, ARKitScenes~\cite{dehghan2021arkitscenes},
DL3DV~\cite{ling2024dl3dv}, WildRGBD~\cite{xia2024rgbdobjectswildscaling},
MegaDepth~\cite{MegaDepthLi18}, ScanNet++~\cite{yeshwanth2023scannet++},
MapFree~\cite{arnold2022mapfreevisualrelocalizationmetric},
TartanAir~\cite{wang2020tartanairdatasetpushlimits},
BlendedMVS~\cite{yao2020blendedmvslargescaledatasetgeneralized}, and
HyperSim~\cite{roberts2021hypersimphotorealisticsyntheticdataset}.

\paragraph{Data preparation.}
During training, we independently sample the availability of RGB,
depth, and camera pose/intrinsic priors for each view, with each
modality dropped with probability 0.5. We ensure that every processed
view retains at least one valid visual observation, either RGB or
depth. We additionally augment depth using random pixel dropout,
scale perturbations, and additive noise, and perturb camera poses and
intrinsics with random noise.

\section{Robustness Benchmark Protocol}

\subsection{Benchmark overview}

Our benchmark evaluates several practical failure modes, including
corrupted priors, incorrectly associated priors, missing RGB
observations, and estimated real-world priors. We also measure how
inference time and memory consumption scale with sequence length.
Table~\ref{tab:benchmark_overview} summarizes the complete benchmark.

\paragraph{Prior corruption levels.}
We add 3 different levels of noise to all methods in corrupted priors evaluation scenario.
For depth priors, mild, medium, and strong corruption respectively apply a
scale bias of $\pm[0,3]\%$, $\pm[3,7]\%$, and $\pm[7,10]\%$; relative
Gaussian noise with $\sigma_d/d$ in $[1,2]\%$, $[3,5]\%$, and $[5,8]\%$;
pixel dropout rates of $[2,5]\%$, $[5,10]\%$, and $[10,20]\%$; and outlier
rates of $[0,1]\%$, $[1,2]\%$, and $[2,5]\%$.

For camera priors, the three levels apply rotation errors of
$1$--$3^\circ$, $3$--$5^\circ$, and $5$--$10^\circ$; translation errors of
$2$--$5\%$, $5$--$10\%$, and $10$--$20\%$ relative to displacement
from the first camera; focal-length perturbations of $\pm1$--$3\%$, $\pm3$--$5\%$, and
$\pm5$--$10\%$; and principal-point shifts of $\pm0.5$--$1\%$,
$\pm1$--$2\%$, and $\pm2$--$4\%$ of the image dimensions.
RGB remains clean, and depth, camera, and joint corruption are evaluated
separately. Magnitudes are sampled uniformly per frame; scale bias,
focal-length changes, and principal-point shifts have random signs.
The first camera pose is unchanged. Rotation perturbations have random axes,
and translation perturbations have random directions. These are independent
pose errors rather than accumulated SLAM drift. Depth outliers are replaced
by uniformly sampled values within the remaining valid depth range.

\section{Additional Quantitative Results}

\subsection{Camera Pose Estimation}

Table~\ref{tab:nrgbd_trajectory_v350} evaluates trajectory estimation on
NeuralRGBD (nRGBD) with RGB-only and RGB+Depth inputs using absolute
trajectory error (ATE), rotational relative pose error (RPE-R), and
translational relative pose error (RPE-T).

Depth guidance consistently improves all three Robust3R metrics:
ATE decreases from 0.046 to 0.043\,m, RPE-R from 0.427 to
0.409$^\circ$, and RPE-T from 0.031 to 0.030\,m. Robust3R ranks
second on all three RGB-only metrics and on both relative pose metrics
with depth, demonstrating competitive trajectory accuracy while
benefiting from additional geometric guidance.

\par\smallskip\noindent
\begin{minipage}{\columnwidth}
    \centering
    \fontsize{8}{10}\selectfont
    \setlength{\tabcolsep}{3.5pt}
    \renewcommand{\arraystretch}{1.25}
    \captionof{table}{\textbf{Trajectory estimation on nRGBD.}
    We compare RGB-only inference with RGB+Depth. Bold and underline mark
    the best and second-best result, respectively, within each input
    configuration and metric.}
    \label{tab:nrgbd_trajectory_v350}
    \begin{tabular}{lcc|cc|cc}
        \toprule
        & \multicolumn{2}{c|}{ATE (m) $\downarrow$}
        & \multicolumn{2}{c|}{RPE-R ($^\circ$) $\downarrow$}
        & \multicolumn{2}{c}{RPE-T (m) $\downarrow$} \\
        \cmidrule(lr){2-3}
        \cmidrule(lr){4-5}
        \cmidrule(lr){6-7}
        Method
        & RGB & RGB+D
        & RGB & RGB+D
        & RGB & RGB+D \\
        \midrule
        Pow3R
        & 0.080 & \underline{0.041}
        & \textbf{0.382} & \textbf{0.280}
        & 0.067 & 0.043 \\
        MapAnything
        & \textbf{0.038} & \textbf{0.028}
        & 0.474 & 0.459
        & \textbf{0.029} & \textbf{0.016} \\
        Robust3R
        & \underline{0.046} & 0.043
        & \underline{0.427} & \underline{0.409}
        & \underline{0.031} & \underline{0.030} \\
        \bottomrule
    \end{tabular}
\end{minipage}
\par\smallskip

\paragraph{Camera pose refinement.}
We evaluate the main 512px Robust3R model on 7Scenes with corrupted pose
priors, clean intrinsics, and no depth guidance. Table~\ref{tab:pose_refinement}
compares the input and predicted trajectories using Sim(3)-aligned ATE.
Robust3R improves pose priors under medium and strong corruption, while
slightly increasing error under mild corruption. Predicted ATE remains
below the RGB-only reference of 0.0710\,m at all three severities.

\par\smallskip\noindent
\begin{minipage}{\columnwidth}
    \centering
    \small
    \setlength{\tabcolsep}{6pt}
    \renewcommand{\arraystretch}{1.25}
    \captionof{table}{\textbf{Input versus predicted camera ATE on 7Scenes.}
    Sim(3)-aligned ATE in metres for the main 512px model with clean
    intrinsics and no depth guidance. RGB-only ATE is 0.0710\,m.}
    \label{tab:pose_refinement}
    \begin{tabular}{lcc}
        \toprule
        Pose corruption & Input ATE $\downarrow$ & Predicted ATE $\downarrow$ \\
        \midrule
        Mild & 0.0309 & 0.0338 \\
        Medium & 0.0652 & 0.0428 \\
        Strong & 0.1373 & 0.0683 \\
        \bottomrule
    \end{tabular}
\end{minipage}
\par\smallskip

\subsection{Inference Efficiency}

We compare the inference efficiency of Robust3R, MapAnything,
and Pow3R on 25-frame sequences on NVIDIA A40. All methods are evaluated at their closest patch-compatible resolution: 512 for Robust3R, CUT3R, Pow3R, and 518 for MapAnything. Runtime is measured over the complete reconstruction pipeline, including all method-specific processing required to produce the evaluated reconstruction. Peak VRAM is measured as the maximum GPU memory consumption during inference.

As shown in Table~\ref{tab:inference_efficiency}, Robust3R
processes a 25-frame sequence in 2.5\,s, corresponding to
0.10\,s per frame or 10.0 FPS. This is $2.0\times$ faster than
MapAnything and $14.8\times$ faster than Pow3R. Robust3R
requires 7.2\,GB of VRAM, only 0.5\,GB more than Pow3R,
while MapAnything requires 19.0\,GB. Robust3R therefore combines the
highest throughput among the compared methods with memory use close
to Pow3R and approximately 62\% below MapAnything.

The efficiency advantage follows from the recurrent formulation:
frames are processed incrementally through a fixed-size scene
state, without constructing a global attention graph over the
complete sequence. This permits efficient causal processing while
retaining support for optional depth and camera guidance.

\par\smallskip\noindent
\begin{minipage}{\columnwidth}
    \centering
    \small
    \setlength{\tabcolsep}{5pt}
    \renewcommand{\arraystretch}{1.25}
    \captionof{table}{\textbf{Inference efficiency on 25-view sequences.}
    All methods are evaluated on the same GPU. Runtime includes the
    complete reconstruction pipeline.}
    \label{tab:inference_efficiency}
    \begin{tabular}{lccc}
        \toprule
        Method
        & \shortstack{Time / 25 views\\(s) $\downarrow$}
        & FPS $\uparrow$
        & \shortstack{Peak VRAM\\(GB) $\downarrow$} \\
        \midrule
        Pow3R
        & 37.0
        & 0.68
        & \textbf{6.7} \\

        MapAnything
        & \underline{5.0}
        & \underline{5.0}
        & 19.0 \\

        Robust3R
        & \textbf{2.5}
        & \textbf{10.0}
        & \underline{7.2} \\
        \bottomrule
    \end{tabular}
\end{minipage}
\par\smallskip

\subsection{Incorrectly Associated Priors}
Table~\ref{tab:incorrect_priors} evaluates a distinct failure mode in which
25\% of frames receive priors associated with another RGB observation.
These priors remain individually plausible but conflict with the current
visual evidence, testing robustness to incorrect associations.

Robust3R achieves the lowest Chamfer distance under depth, camera, and
joint depth-camera mismatch. The advantage is largest under joint
mismatch: Robust3R obtains 0.061, compared with 0.216 for MapAnything
and 0.243 for Pow3R.

\par\smallskip\noindent
\begin{minipage}{\columnwidth}
    \centering
    \small
    \setlength{\tabcolsep}{3.5pt}
    \renewcommand{\arraystretch}{1.2}

    \captionof{table}{
        \textbf{Robustness to incorrectly associated priors on
        nRGBD 25-view sequences.}
        For 25\% of frames, the indicated priors are replaced by
        priors associated with another observation. We report Chamfer
        distance; parentheses show degradation relative to the
        corresponding correct-prior configuration. Bold indicates
        the lowest Chamfer in each setting.
    }
    \label{tab:incorrect_priors}

    \begin{tabular}{@{}lcc@{}}
        \toprule
        Method & Correct & 25\% incorrect \\
        \midrule
        \multicolumn{3}{@{}l}{\textbf{Depth prior}} \\
        MapAnything & 0.0270 & 0.0645 (+139.0\%) \\
        Pow3R & \textbf{0.0180} & 0.0744 (+313.6\%) \\
        Robust3R & 0.0200 & \textbf{0.0354 (+77.0\%)} \\
        \addlinespace[4pt]
        \multicolumn{3}{@{}l}{\textbf{Camera prior}} \\
        MapAnything & 0.0740 & 0.1900 (+156.8\%) \\
        Pow3R & 0.0680 & 0.1985 (+191.8\%) \\
        Robust3R & \textbf{0.0510} & \textbf{0.0664 (+30.2\%)} \\
        \addlinespace[4pt]
        \multicolumn{3}{@{}l}{\textbf{Depth + Camera priors}} \\
        MapAnything & 0.0240 & 0.2158 (+799.4\%) \\
        Pow3R & \textbf{0.0170} & 0.2434 (+1331.6\%) \\
        Robust3R & 0.0220 & \textbf{0.0610 (+177.4\%)} \\
        \bottomrule
    \end{tabular}

    \vspace{2pt}
    \begin{minipage}{\linewidth}
        \footnotesize
        Degradation percentages are computed relative to the corresponding
correct-prior values shown in the same table.
    \end{minipage}
\end{minipage}
\par\smallskip

\subsection{Depth Observation Encoder Ablation}

Table~\ref{tab:modality_ablation} reports validation loss on held-out
Waymo and ScanNet++ data, complementing the main-paper scene-level Chamfer
ablation. Replacing the depth observation encoder with a learned observation
embedding increases depth-only validation loss on both datasets,
while RGB-only results remain similar. This control measures the
benefit of depth observation information, rather than comparing alternative
depth-encoder designs.

\par\smallskip\noindent
\begin{minipage}{\columnwidth}
    \centering
    \small
    \setlength{\tabcolsep}{6pt}
    \renewcommand{\arraystretch}{1.25}

    \captionof{table}{
        \textbf{Ablation of the depth observation encoder.}
        Validation loss on held-out Waymo~\cite{sun2020scalability} and
        ScanNet++~\cite{yeshwanth2023scannet++}. Depth Only denotes
        complete RGB dropout. Bold marks the lower loss for each
        dataset and input configuration.
    }
    \label{tab:modality_ablation}

    \begin{tabular}{@{}lcc@{}}
        \toprule
        Method
        & \shortstack{RGB\\Only}
        & \shortstack{Depth\\Only} \\
        \midrule

        \multicolumn{3}{@{}l}{\textbf{Waymo}} \\
        Robust3R(Ours)
        & \textbf{27.73}
        & \textbf{34.91} \\
        w/o Depth Encoder
        & 27.90
        & 39.88 \\

        \addlinespace[3pt]
        \multicolumn{3}{@{}l}{\textbf{ScanNet++}} \\
        Robust3R(Ours)
        & 1.03
        & \textbf{3.55} \\
        w/o Depth Encoder
        & \textbf{1.01}
        & 6.31 \\

        \bottomrule
    \end{tabular}
\end{minipage}
\par\smallskip